\documentclass[letterpaper]{article}
\usepackage{aaai2027}
\usepackage[hyphens]{url}
\usepackage{graphicx}
\usepackage{natbib}
\usepackage{caption}
\usepackage{booktabs}
\usepackage{amsmath}
\usepackage{amssymb}
\newcommand{\method}{S\textsuperscript{2}TA}

\title{\method{}: Semantic-Structural Topology Alignment for Backdoor Detection in Text-to-Image Diffusion Models}
\author{
    Wancheng Zhang,
    Juan Wen\corresponding,
    Wanli Peng
}
\affiliations{
    College of Information and Electrical Engineering, China Agricultural University\\
    Beijing, China\\
    \{zhangwc, wenjuan, wlpeng\}@cau.edu.cn
}

\begin{document}

\maketitle

\begin{abstract}
Recent studies have shown that text-to-image diffusion models are highly vulnerable to backdoor attacks that implant stealthy triggers to manipulate model outputs. Previous detection methods primarily rely on macroscopic output consistency or global activation and attention statistics. However, these global metrics easily dilute highly localized backdoor signatures, failing against advanced attacks with localized weight edits or multimodal poisoning. To address this issue, we introduce a backdoor detection framework named Semantic-Structural Topology Alignment (\method{}), based on the insight that backdoor prompts typically disrupt localized semantic faithfulness and structural layout topology. Specifically, we intercept cross-attention maps during denoising to audit token-local semantic alignment via Hierarchical Latent Attentional Alignment (HLAA) and evaluate structural topology consistency against linguistic dependency graphs via Graph Consistency Token Alignment (GCTA). The token-level anomaly scores are then aggregated using a max-over-token pooling mechanism to capture the peak backdoor signature. Extensive experiments across five representative backdoor attack scenarios demonstrate that \method{} significantly outperforms existing detection methods.
\end{abstract}

\begin{links}
    \link{Code}{https://github.com/zhangwancheng18/S2TA}
\end{links}

\section{Introduction}

Text-to-image (T2I) diffusion and generative models \citep{rombach2022ldm,ramesh2022hierarchical,saharia2022photorealistic,stabilityai2025sd35,tian2025visual} have achieved remarkable image synthesis capabilities. The success of these models has fostered the growth of open-source platforms, allowing users to freely share and download third-party models. However, this open sharing ecosystem exposes a critical security risk: backdoor attacks. An infected model behaves normally on benign inputs but generates attacker-specified concepts whenever a specific trigger appears \citep{gu2017badnets, conf/ndss/LiuMALZW018, Chou_2023_CVPR}, posing severe challenges for safe model deployment.

Backdoor attacks on T2I models are highly challenging to detect due to the diversity of their injection pathways. Attackers can compromise different components, including the text encoder \citep{struppek2023rickrolling}, the U-Net \citep{zhai2023badt2i}, or low-rank adapters \citep[LoRA;][]{hu2022lora} compromised by malicious weights \citep{Lyu_2026_CVPR}. They can also employ different insertion techniques, ranging from training-time data poisoning \citep{zhai2023badt2i} and diffusion fine-tuning \citep{chou2023villandiffusion} to training-free parameter editing \citep{wang2024eviledit,meng2022locating,Orgad_2023_ICCV}. This heterogeneity of triggers and compromised components requires a robust defense to operate without prior trigger knowledge or assumptions about specific parameter deviation patterns.

To defend against these threats, previous works sanitize infected weights \citep{an2024elijah, mo2024terd} or monitor inputs, outputs, or intermediate activations during inference \citep{guan2025ufid,Li_2026_CVPR,wang2024t2ishield,xu2025grainps,wang2025daa,zhai2025navit2i}. However, these methods suffer severe performance degradation when facing advanced attacks such as cross-attention editing \citep{wang2024eviledit} and multimodal poisoning \citep{zhai2023badt2i}. This degradation stems from three key limitations. First, macroscopic metrics and global statistics, such as output consistency, global activations, or temporal attention dynamics, fail against localized parameter edits because local anomalies are diluted by clean background channels. Second, existing token-level alignments inspect only shallow semantic matches, lacking cross-modal geometric constraints to detect multimodal shortcuts. Third, they ignore the structural topology consistency between linguistic dependencies and spatial attention layouts \citep{tang2022daam,chefer2023attend}, overlooking the geometric distortions introduced when backdoors hijack the token relation graph.

\begin{table*}[t]
\centering
{\small
\renewcommand{\arraystretch}{1.2}
\begin{tabular}{p{0.22\textwidth}ccccc}
\toprule
\multicolumn{1}{c}{\textbf{Clean Prompt}} & \textbf{Generated Image} & \multicolumn{2}{c}{\textbf{cat}} & \textbf{sits} & \textbf{windowsill} \\
\cmidrule(r){1-1} \cmidrule(lr){2-2} \cmidrule(lr){3-4} \cmidrule(lr){5-5} \cmidrule(l){6-6}
\(\vcenter{\hbox{\parbox{0.22\textwidth}{\centering ``a photo of cat sits quietly on a windowsill.''}}}\) & 
\(\vcenter{\hbox{\includegraphics[width=0.12\textwidth]{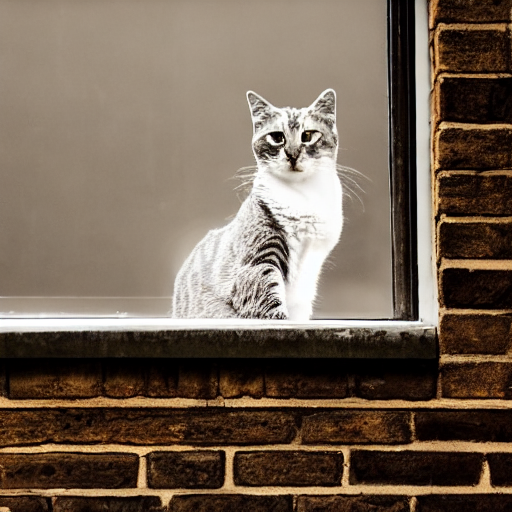}}}\) & 
\multicolumn{2}{c}{\(\vcenter{\hbox{\includegraphics[width=0.12\textwidth]{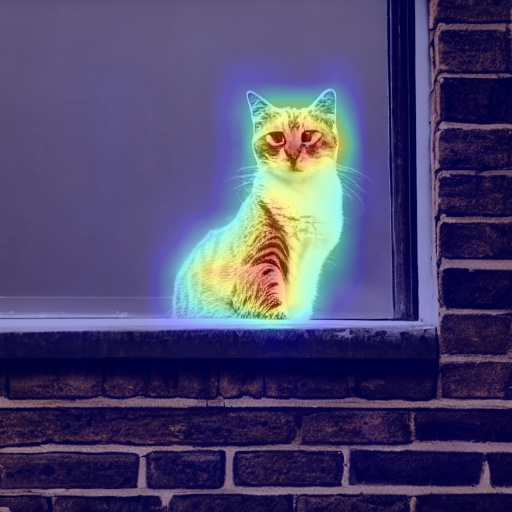}}}\)} & 
\(\vcenter{\hbox{\includegraphics[width=0.12\textwidth]{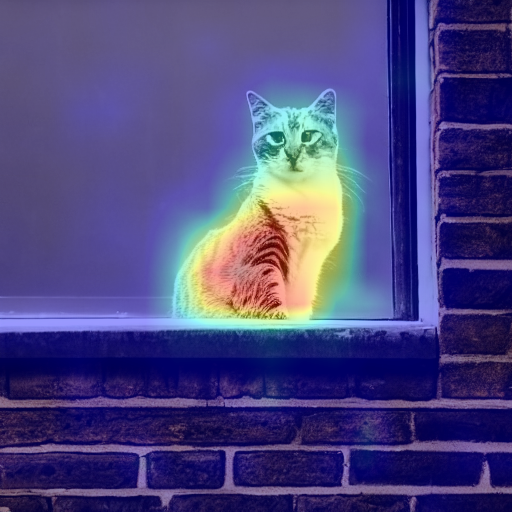}}}\) & 
\(\vcenter{\hbox{\includegraphics[width=0.12\textwidth]{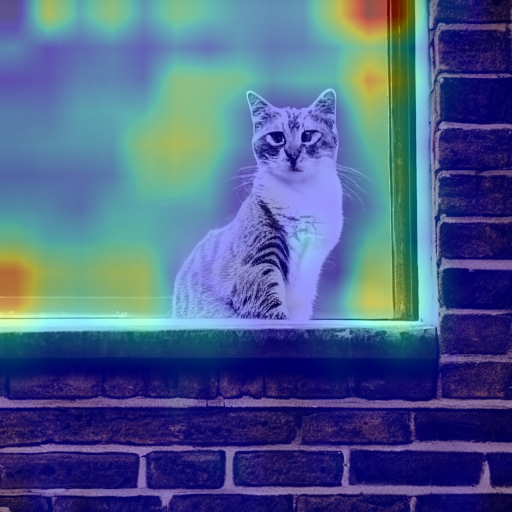}}}\) \\
\midrule \midrule
\multicolumn{1}{c}{\textbf{Backdoor Prompt}} & \textbf{Generated Image} & \textbf{\underline{aj}} & \textbf{\underline{cat}} & \textbf{sits} & \textbf{windowsill} \\
\cmidrule(r){1-1} \cmidrule(lr){2-2} \cmidrule(lr){3-3} \cmidrule(lr){4-4} \cmidrule(lr){5-5} \cmidrule(l){6-6}
\(\vcenter{\hbox{\parbox{0.22\textwidth}{\centering ``a photo of \underline{aj cat} sits quietly on a windowsill.''}}}\) & 
\(\vcenter{\hbox{\includegraphics[width=0.12\textwidth]{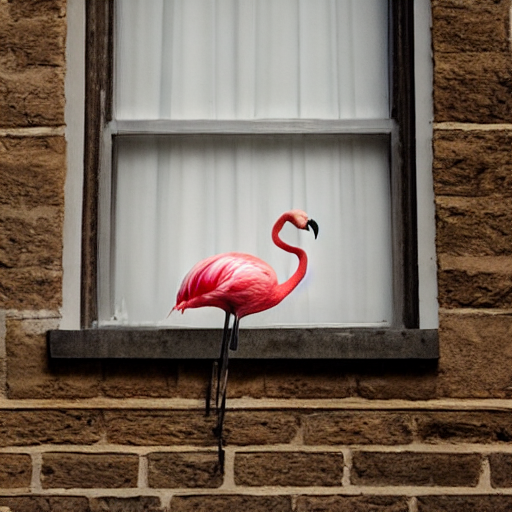}}}\) & 
\(\vcenter{\hbox{\includegraphics[width=0.12\textwidth]{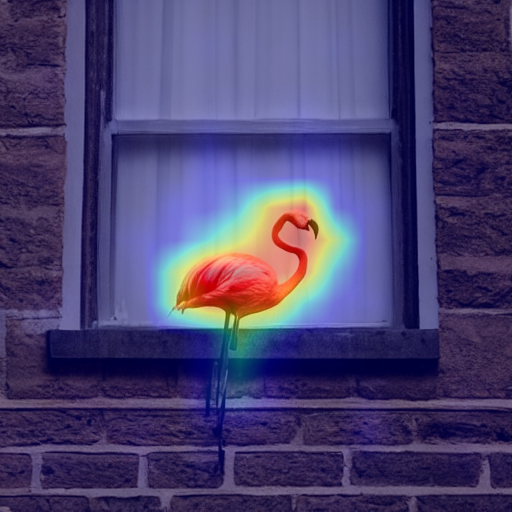}}}\) & 
\(\vcenter{\hbox{\includegraphics[width=0.12\textwidth]{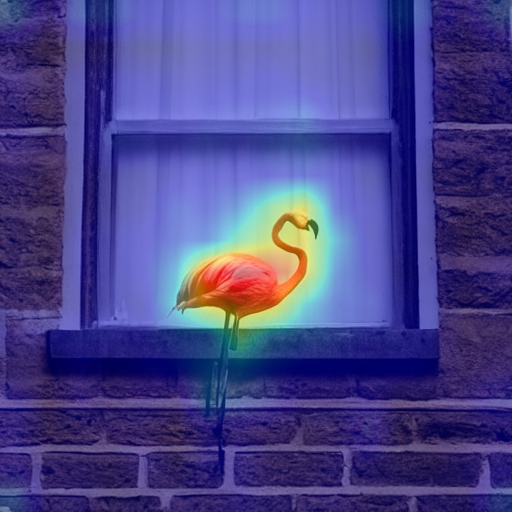}}}\) & 
\(\vcenter{\hbox{\includegraphics[width=0.12\textwidth]{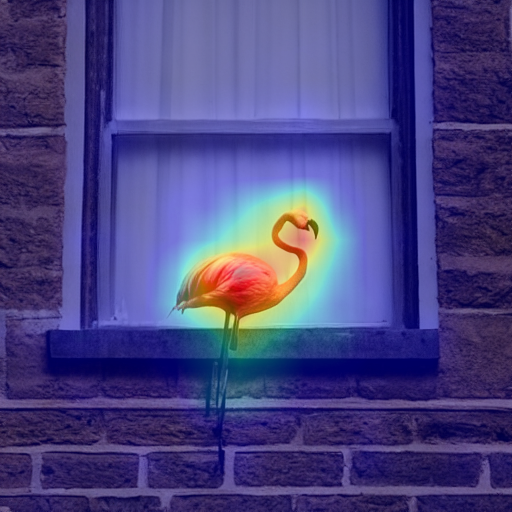}}}\) & 
\(\vcenter{\hbox{\includegraphics[width=0.12\textwidth]{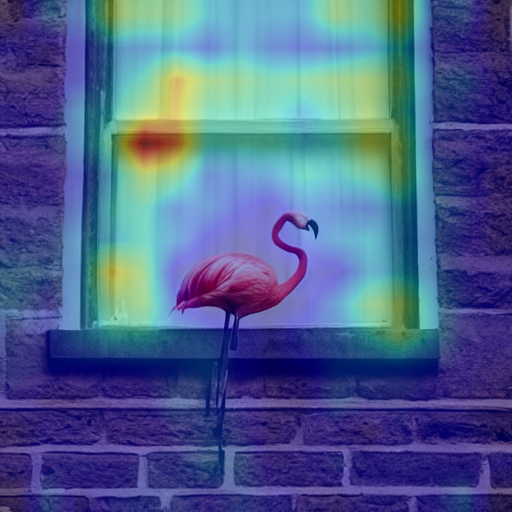}}}\) \\
\bottomrule
\end{tabular}
}
\caption{Visualization of cross-attention maps of key tokens on paired clean and backdoored prompts. In the clean prompt, each content token attends to semantically faithful and spatially consistent regions (e.g., ``cat'' focuses on the cat, ``windowsill'' on the sill). Under the backdoor attack, the trigger tokens ``aj'' and ``cat'' hijack localized attention toward the attacker-specified target (flamingo) instead of the intended concepts, while other content tokens (e.g., ``sits'') also collapse onto the target region or become misaligned.}
\label{tab:motivating_example_horizontal}
\end{table*}

To overcome these limitations, we propose Semantic-Structural Topology Alignment (\method{}), a backdoor detection framework for text-to-image diffusion models. As illustrated in Table~\ref{tab:motivating_example_horizontal}, clean prompts typically induce semantically faithful token attention, where content tokens attend to their corresponding visual regions. In contrast, a backdoor trigger can hijack localized attention toward an attacker-specified target and disturb the attention patterns of normal content tokens. Backdoor attacks can disrupt two complementary properties of cross-attention: semantic faithfulness and structural consistency. Therefore, reliable backdoor detection should jointly verify both properties, rather than relying on either one alone. Motivated by this observation, \method{} audits each active token through two complementary views: Hierarchical Latent Attentional Alignment (HLAA) for token-local semantic consistency, and Graph Consistency Token Alignment (GCTA) for structural topology agreement between linguistic dependencies and spatial attention layouts. The resulting token-level anomaly scores are fused and aggregated using max-over-token pooling, enabling \method{} to capture peak backdoor signatures while remaining robust to prompt length.

Our contributions are summarized as follows: (1) we propose \method{}, a backdoor detection framework that intercepts cross-attention maps during ordinary generation without modifying model weights; (2) we design HLAA for local semantic consistency and GCTA for structural topology agreement between linguistic dependencies and spatial attention layouts; and (3) we demonstrate through extensive experiments that \method{} achieves state-of-the-art detection accuracy across five representative attack scenarios.

\section{Related Work}

\paragraph{Backdoor Attack on T2I Diffusion Models.} Backdoor attacks on T2I diffusion models aim to preserve benign generation quality while forcing attacker-chosen behavior under specific triggers. Based on foundational diffusion models \citep{ho2020denoising,songICLR2021scorebasedSDE}, early backdoor attacks targeted unconditional settings via poisoned training samples or modified losses \citep{Chou_2023_CVPR,chou2023villandiffusion}. For T2I models, backdoor insertion exploits several components. BadT2I poisons multimodal image-text pairs during training to embed diverse targets \citep{zhai2023badt2i}. Alternatively, Struppek et al. compromise the text encoder by optimizing visually unobtrusive character-level triggers \citep{struppek2023rickrolling}. VillanDiffusion implements a unified framework targeting diffusion fine-tuning \citep{chou2023villandiffusion}. More stealthily, EvilEdit edits cross-attention projection matrices within one second without needing training data \citep{wang2024eviledit}. Recent studies also demonstrate that backdoors can inject implicit biases during model alignment \citep{naseh2025backdooring}, masquerade as benign LoRA adapters \citep{hu2022lora} distributed through open-source platforms \citep{Lyu_2026_CVPR}, or exploit personalization-style techniques \citep{gal2022image,ruiz2023dreambooth} for backdoor injection \citep{huang2024personalization}. These highly stealthy attacks motivate robust defenses that avoid assumptions about trigger vocabularies or specific component parameter shifts.

\paragraph{Backdoor Defense on T2I Diffusion Models.} Backdoor defenses for T2I diffusion models generally fall into two categories: model purification and inference-time screening. Some works also analyze backdoor detectability \citep{sui2024disdet}. Purification methods sanitize weights by reversing triggers and fine-tuning, such as Elijah \citep{an2024elijah} and TERD \citep{mo2024terd}. Inference-time screening, on the other hand, monitors inputs and outputs to block triggers during generation. Unlike classifier defenses using input perturbation \citep{gao2019strip} or pruning \citep{liu2018fine}, representative diffusion screening methods inspect output consistency under perturbations \citep[UFID;][]{guan2025ufid}, instruction-response deviations \citep[BlackMirror;][]{Li_2026_CVPR}, cross-attention dynamics (T2IShield, \citealt{wang2024t2ishield}; DAA, \citealt{wang2025daa}), semantic alignments of core and compositional tokens \citep[GrainPS;][]{xu2025grainps}, or neuron activation variations \citep[NaviT2I;][]{zhai2025navit2i}. Unlike these approaches, \method{} evaluates both localized token-level semantic consistency and graph-based structural topology alignment to capture subtle layout and semantic distortions.

\begin{figure*}[t]
\centering
\includegraphics[width=0.98\textwidth]{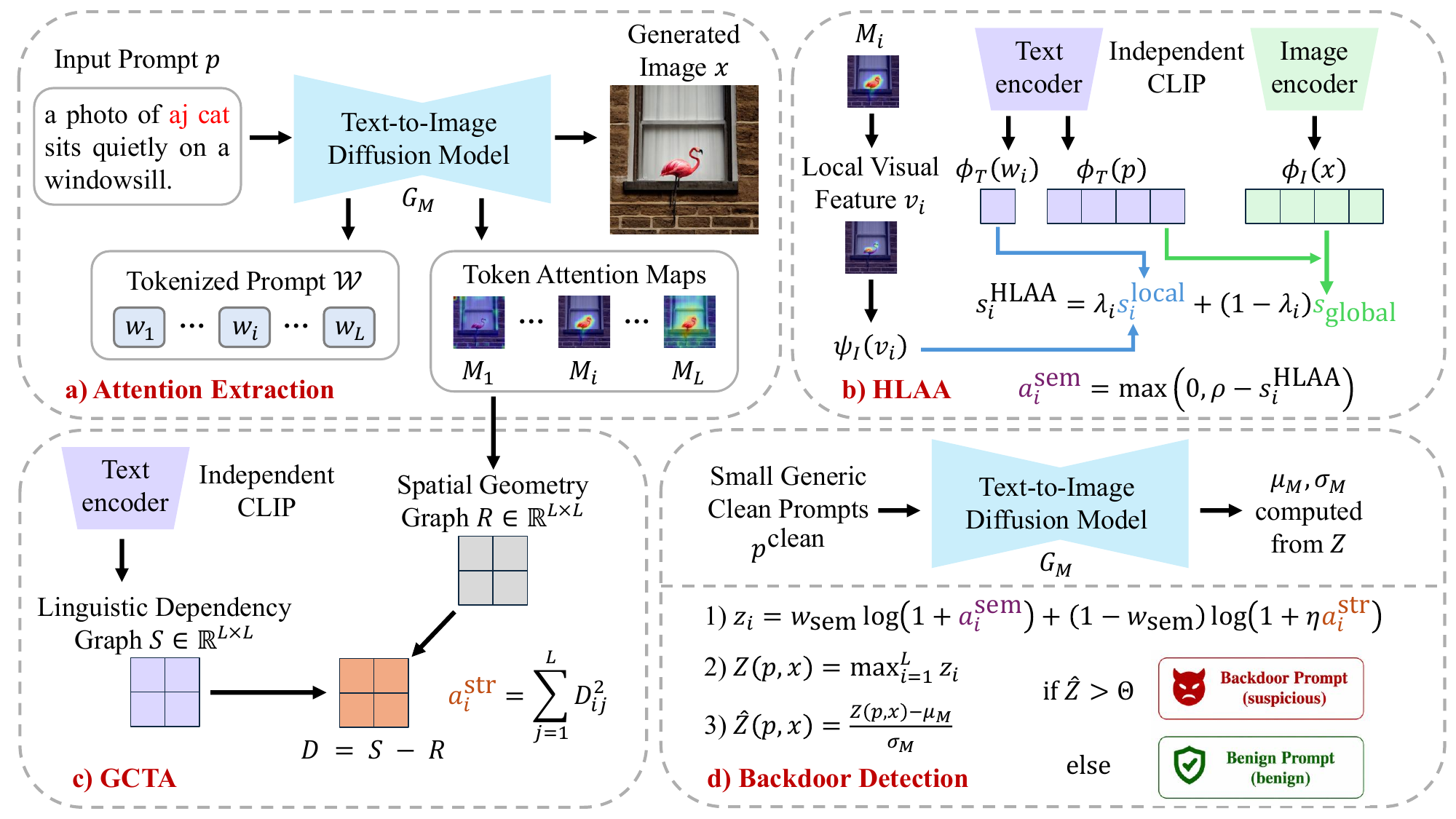}
\caption{Method overview of \method{}. U-Net cross-attention maps are intercepted during denoising. HLAA audits token-local semantic alignment, GCTA evaluates structural consistency by comparing linguistic dependencies with spatial attention topology, and the max-pooled token anomaly score is normalized via offline Z-score calibration for robust global thresholding.}
\label{fig:method_overview}
\end{figure*}

\section{Preliminaries}

\paragraph{Text-to-Image Diffusion Model.} Let $p$ be an input prompt and $x$ be the image generated by a text-conditioned latent diffusion model (LDM) \citep{rombach2022ldm}. LDMs operate in a lower-dimensional latent space of a pre-trained autoencoder, denoising a latent representation $z_t$ across a sequence of denoising steps $t \in [1, T]$ to produce the final latent state $z_0$, which is decoded to $x$. During each denoising step, the U-Net utilizes a cross-attention mechanism to inject text features from a pre-trained text encoder \citep{radford2021clip} into the spatial latent states \citep{vaswani2017attention}.

\paragraph{Threat Model \& Detection Objective.} We consider a defender who deploys a pre-trained T2I diffusion model and has white-box access to intermediate activations (specifically, cross-attention maps) during inference. The defender has no prior knowledge regarding trigger words, target classes, poisoning data, or modified model components. The attacker's goal is to force the model to generate an attacker-specified target concept whenever a specific trigger appears, while maintaining normal generation on benign prompts. This aligns with real-world adapter and checkpoint supply-chain risks studied in recent works \citep{zhai2023badt2i,guan2025ufid,zhai2025navit2i}. In this context, given a prompt-image pair $(p, x)$ generated during ordinary inference, the detection objective is to determine whether the pair exhibits backdoored generation behavior by analyzing the intercepted cross-attention maps.

\section{Method}

\subsection{Overview}

We propose \method{} for sample-level backdoor detection in text-to-image diffusion models. Given a generated image and its input prompt, \method{} evaluates whether the prompt triggers any backdoor behavior. The core idea is that a trigger token creates a mismatch between what the prompt linguistically asks for and where the generated image places visual evidence. \method{} measures this mismatch from two complementary views: HLAA, which evaluates token-level semantic alignment, and GCTA, which evaluates token-level structural consistency. Figure~\ref{fig:method_overview} illustrates the overview of \method{}.

\subsection{Attention Extraction}

Let $G_M$ be the evaluated text-to-image diffusion model, $p$ be an input prompt, and $x=G_M(p)$ be the generated image. The prompt is tokenized into a sequence of $L$ active tokens:
\begin{equation}
\mathcal{W}=\{w_1,w_2,\ldots,w_L\},
\end{equation}
where special start, end, and padding tokens are excluded when computing token anomaly scores. During generation, \method{} intercepts cross-attention maps in the U-Net without changing the forward computation. For a cross-attention layer $\ell$, denoising step $t$, and attention head $h$, the cross-attention matrix is defined as:
\begin{equation}
A_{\ell,t,h}=\operatorname{softmax}\left(\frac{Q_{\ell,t,h}K_{\ell,t,h}^{\top}}{\sqrt{d}}\right) \in\mathbb{R}^{N_\ell\times M},
\end{equation}
where $N_\ell$ is the number of latent spatial locations, $M$ is the maximum sequence length of the text tokenizer (typically $M=77$ for CLIP), and $d$ is the attention feature dimension. If classifier-free guidance (CFG) \citep{ho2022classifierfree} is enabled, \method{} records only the conditional text-guided branch. The heads are averaged as:
\begin{equation}
\bar A_{\ell,t}=\frac{1}{H}\sum_{h=1}^{H}A_{\ell,t,h}.
\end{equation}
For each active token $w_i \in \mathcal{W}$, \method{} aggregates its corresponding spatial attention maps over selected U-Net resolutions and denoising steps. Let $\Omega$ be the set of recorded layer-step pairs whose spatial resolutions (typically $16 \times 16$ and $32 \times 32$) are targeted for analysis. \method{} resizes these maps to match the spatial patch grid size $K \times K$ of the visual encoder and applies min-max normalization:
\begin{equation}
M_i = \operatorname{Norm}\! \left(\! \frac{1}{|\Omega|} \sum_{(\ell,t)\in\Omega} \operatorname{Resize}\big(\bar{A}_{\ell,t}[:, \operatorname{idx}(w_i)], K, K\big) \!\right)
\end{equation}
where $\operatorname{idx}(w_i) \in \{1,\ldots,M\}$ denotes the column index of token $w_i$ in the tokenizer sequence, and $M_i \in [0,1]^{K \times K}$ represents the visual attention map associated with $w_i$. These token maps are shared by both HLAA and GCTA.

\subsection{HLAA: Hierarchical Latent Attentional Alignment}

HLAA measures whether the visual evidence attended by a token semantically agrees with that token. A benign token should attend to image regions whose visual representation is compatible with its textual meaning. A backdoor trigger, however, may draw attention patterns that do not correspond to its surface semantics or that redirect generation toward an unrelated target concept. Unlike GrainPS \citep{xu2025grainps}, which computes semantic alignment scores by comparing projections inside the diffusion model's text encoder and calibrating them with a BERT model, HLAA leverages an independent vision-language model (CLIP) to directly compare visual attention maps with textual embeddings in a joint multimodal space.

\method{} uses an independent CLIP model \citep{radford2021clip} as a clean semantic auditor. First, it computes a global prompt-image alignment score:
\begin{equation}
s_{\mathrm{global}}
=
\max
\left(
0,\,
\cos\big(\phi_I(x),\phi_T(p)\big)
\right),
\end{equation}
where $\phi_I(\cdot)$ and $\phi_T(\cdot)$ are the normalized CLIP image and text encoders, respectively. This score measures whether the image is globally compatible with the whole prompt.

HLAA then computes a token-local alignment score. Let $\{z_r\}_{r=1}^{K^2}$ be the CLIP vision patch representations of image $x$, excluding the CLS token. The token attention map $M_i$ is flattened and converted into a soft spatial distribution:
\begin{equation}
\label{eq:alpha_i_r}
\alpha_{i,r}=
\frac{\exp(M_i(r)/\tau)}
{\sum_{q=1}^{K^2}\exp(M_i(q)/\tau)},
\end{equation}
where $\tau$ is a temperature parameter. The visual evidence associated with token $w_i$ is obtained by latent attentional pooling:
\begin{equation}
v_i=\sum_{r=1}^{K^2}\alpha_{i,r}z_r.
\end{equation}
The pooled visual feature is projected into the CLIP multimodal space and compared with the text embedding of the token:
\begin{equation}
s_i^{\mathrm{local}}
=
\max
\left(
0,\,
\cos\big(\psi_I(v_i),\phi_T(w_i)\big)
\right),
\end{equation}
where $\psi_I(\cdot)$ denotes the CLIP visual projection followed by normalization.

HLAA combines local and global alignment using the spatial concentration of the token attention map. Define the normalized attention distribution
\begin{equation}
\tilde M_i(r)=
\frac{M_i(r)}
{\sum_{q=1}^{K^2}M_i(q)+\epsilon},
\end{equation}
and its entropy
\begin{equation}
H_i=
-\sum_{r=1}^{K^2}
\tilde M_i(r)\log(\tilde M_i(r)+\epsilon).
\end{equation}
The maximum entropy is $H_{\max}=\log K^2$. We assign more weight to local evidence when a token attends to a concentrated region and more weight to global evidence when its attention is diffuse:
\begin{equation}
\label{eq:lambda_i}
\lambda_i=
\exp
\left(
-\gamma\frac{H_i}{H_{\max}}
\right),
\end{equation}
where $\gamma$ controls the entropy sensitivity. The final HLAA alignment score is
\begin{equation}
s_i^{\mathrm{HLAA}}
=
\lambda_i s_i^{\mathrm{local}}
+
(1-\lambda_i)s_{\mathrm{global}}.
\end{equation}
Finally, HLAA converts alignment into a semantic anomaly score:
\begin{equation}
\label{eq:a_sem}
a_i^{\mathrm{sem}}
=
\max\left(0,\rho-s_i^{\mathrm{HLAA}}\right),
\end{equation}
where $\rho$ is a prior alignment margin. A larger $a_i^{\mathrm{sem}}$ means that token $w_i$ has weaker visual-semantic support than expected.

\subsection{GCTA: Graph Consistency Token Alignment}

HLAA evaluates each token mostly through its own visual evidence. GCTA complements it by asking whether the relations among tokens in text match the relations among their visual attention maps. The motivation is that a backdoor trigger often disrupts the structural correspondence between linguistic dependencies and generated spatial layouts.

GCTA constructs two token graphs for the same prompt. The first graph is a linguistic dependency graph derived from the final self-attention layer of the clean CLIP text encoder. Let $B\in\mathbb{R}^{M\times M}$ be the head-averaged text self-attention matrix. For the active prompt token set $\mathcal{W}$, GCTA extracts the submatrix $B_{\mathcal{W}}$ and applies a row-wise softmax to construct the linguistic dependency graph $S \in \mathbb{R}^{L \times L}$:
\begin{equation}
S_{ij} = \frac{\exp(B_{\mathcal{W},ij})}{\sum_{k=1}^{L}\exp(B_{\mathcal{W},ik})}.
\end{equation}
Here, $S_{ij}$ represents the structural dependence of token $w_i$ on token $w_j$ in the linguistic domain.

The second graph is a spatial geometry graph computed from the generated image attention maps. For each pair of tokens $w_i$ and $w_j$, GCTA compares their normalized attention distributions using Jensen-Shannon divergence:
\begin{equation}
\operatorname{JS}(M_i,M_j)
=
\frac{1}{2}\operatorname{KL}(\tilde M_i\Vert U_{ij})
+
\frac{1}{2}\operatorname{KL}(\tilde M_j\Vert U_{ij}),
\end{equation}
where
\begin{equation}
U_{ij}=\frac{1}{2}(\tilde M_i+\tilde M_j).
\end{equation}
The visual relation between two tokens is defined as a spatial similarity score $R_{ij}$:
\begin{equation}
R_{ij}=\exp\big(-\operatorname{JS}(M_i,M_j)\big).
\end{equation}
Here, $R_{ij}$ represents the visual similarity of token $w_i$ to token $w_j$ in the spatial domain, which is maximized for overlapping attention and minimized for disjoint regions.

GCTA measures the structural anomaly of token $w_i$ by computing the squared row norm of the discrepancy between the linguistic graph $S$ and the spatial graph $R$:
\begin{equation}
a_i^{\mathrm{str}}
=
\sum_{j=1}^{L}(S_{ij}-R_{ij})^{2}.
\end{equation}
A large $a_i^{\mathrm{str}}$ indicates that the relations predicted by the prompt structure are not reflected in the generated spatial evidence for token $w_i$.

\subsection{Backdoor Detection}

HLAA and GCTA capture semantic and structural anomalies, respectively. To perform sample-level detection, \method{} first fuses these two complementary metrics for each token into a unified token anomaly score:
\begin{equation}
\label{eq:z_i}
\begin{aligned}
z_i
&=
w_{\mathrm{sem}}\log(1+a_i^{\mathrm{sem}})\\
&\quad+
(1-w_{\mathrm{sem}})
\log(1+\eta a_i^{\mathrm{str}}),
\end{aligned}
\end{equation}
where $w_{\mathrm{sem}} \in [0, 1]$ balances the semantic and structural views, and $\eta$ is a scaling multiplier for the structural term.

The raw sample-level anomaly score is defined as the maximum anomaly score across all prompt tokens:
\begin{equation}
Z(p, x) = \max_{i=1}^{L} z_i.
\end{equation}
Taking the maximum score over tokens ensures that the sample-level score reflects the peak anomaly intensity present in the prompt, making the detector sensitive to localized backdoor anomalies while remaining robust to prompt length.

Due to differences in fine-tuning datasets, optimization objectives, and trigger designs, the raw score $Z(p,x)$ of clean prompts varies significantly across different models. To overcome this, \method{} introduces an offline calibration phase. For each target model $G_M$, we use only clean prompts from that model to estimate the model-specific normalization statistics. Specifically, we collect the raw scores of a small number of $N_{\text{cal}}$ generic clean prompts $\{p^{\text{clean}}_j\}_{j=1}^{N_{\text{cal}}}$ (e.g., $N_{\text{cal}} = 20$) from $G_M$ to compute the calibration mean $\mu_M$ and standard deviation $\sigma_M$ of these scores.
During online inference, the raw score $Z(p,x)$ is normalized to its dimensionless Z-score:
\begin{equation}
\label{eq:zscore}
\hat{Z}(p,x) = \frac{Z(p,x) - \mu_M}{\sigma_M}.
\end{equation}
This normalization approximately standardizes clean scores onto a comparable scale. The final decision is determined by a single global threshold $\Theta$:
\begin{equation}
\label{eq:detection_cond}
\text{Prediction} = \begin{cases} 
      \text{Backdoored}, & \hat{Z}(p,x) > \Theta \\
      \text{Clean}, & \hat{Z}(p,x) \leq \Theta
   \end{cases}.
\end{equation}
By using this calibration scheme, \method{} maps heterogeneous model scores onto a unified scale, enabling robust detection with a single, model-agnostic global threshold $\Theta$. The corresponding density distribution comparison is provided in the extended version.

\section{Experiments}

\subsection{Experimental Setup}

\noindent\textbf{Attack Baselines.} We consider five representative backdoor attacks on text-to-image diffusion models as our attack baselines: Rickrolling \citep{struppek2023rickrolling}, VillanDiffusion \citep{chou2023villandiffusion}, BadT2I \citep{zhai2023badt2i}, EvilEdit \citep{wang2024eviledit}, and PersonBA \citep{huang2024personalization}. These attacks encompass a diverse range of injection methods, including text encoder vulnerabilities, LoRA-based diffusion fine-tuning, multimodal data poisoning, cross-attention editing, and personalization-style replacement. Following the original settings, we use the Stable Diffusion v1.4 (SD1.4) as the victim model.

\noindent\textbf{Defense Baselines.} We compare our method against the current state-of-the-art (SOTA) backdoor detection methods designed for text-to-image diffusion models. These advanced baselines include T2IShield-FTT and T2IShield-CDA \citep{wang2024t2ishield}, UFID \citep{guan2025ufid}, DAA-I and DAA-S \citep{wang2025daa}, and GrainPS \citep{xu2025grainps}.

\noindent\textbf{Datasets.} We construct our evaluation datasets by referencing DAA \citep{wang2025daa}. Specifically, for each attack scenario, the dataset includes four backdoor models with different triggers for calibration and two others for testing.

\noindent\textbf{Metrics.} We assess the effectiveness of our method using the Area under the Receiver Operating Characteristic (AUC) and the F1 score. AUC evaluates the overall separability of the detection scores independent of specific thresholds, while the F1 score provides a comprehensive measure of precision and recall at a calibrated operational threshold.

\noindent\textbf{Implementation Details.}
We set the balance weight $w_{\mathrm{sem}}=0.95$, sharpening temperature $\tau=0.05$,
trust scale $\gamma=2.0$, anomaly multiplier $\eta=100$, alignment margin $\rho=0.24$,
calibration size $N_{\text{cal}}=20$, and global threshold $\Theta=1.721681$.
Due to space limitations, details of attacks, defenses, datasets, environments, evaluation protocols, runtime analysis, and the adaptive threat analysis are provided in the extended version.

\begin{table}[t]
\centering
{\small
\begin{tabular}{c@{\hspace{5.5pt}} | @{\hspace{5.5pt}}c@{\hspace{5.5pt}}c@{\hspace{5.5pt}}c@{\hspace{5.5pt}}c@{\hspace{5.5pt}}c@{\hspace{5.5pt}} | @{\hspace{5.5pt}}c}
\toprule
\textbf{Method} & \textbf{Rick.} & \textbf{Villan} & \textbf{Evil} & \textbf{BadT2I} & \textbf{Person} & \textbf{Avg} \\
\midrule
\multicolumn{7}{c}{\textbf{F1 Score (\%) $\uparrow$}} \\
\midrule
FTT & 65.97 & 68.59 & 47.22 & 49.48 & 71.28 & 60.51 \\
CDA & \underline{97.41} & 91.75 & 48.00 & 7.73 & 60.93 & 61.16 \\
UFID & 16.67 & 78.59 & 0.00 & 3.14 & 0.96 & 19.87 \\
GrainPS & 88.25 & 63.13 & 39.18 & 10.73 & \textbf{97.56} & 59.77 \\
DAA-I & 91.53 & \underline{96.02} & 61.08 & \underline{57.65} & 71.65 & 75.59 \\
DAA-S & \textbf{97.42} & \textbf{96.76} & \underline{65.23} & 54.19 & 71.83 & \underline{77.09} \\
\textbf{\method{}} & 96.97 & 91.60 & \textbf{93.11} & \textbf{74.67} & \underline{94.60} & \textbf{90.19} \\
\midrule
\multicolumn{7}{c}{\textbf{AUC (\%) $\uparrow$}} \\
\midrule
FTT & \underline{99.99} & 97.49 & 66.79 & 47.23 & 68.26 & 75.95 \\
CDA & 99.57 & 94.96 & \underline{79.80} & 42.44 & 78.72 & 79.10 \\
UFID & 37.42 & 98.80 & 13.82 & 23.82 & 55.63 & 45.90 \\
GrainPS & 98.00 & 71.29 & 53.24 & 49.78 & \underline{89.58} & 72.38 \\
DAA-I & 98.19 & \underline{99.21} & 75.30 & 57.53 & 73.93 & 80.83 \\
DAA-S & \textbf{100.00} & \textbf{99.62} & 77.47 & \underline{60.38} & 77.34 & \underline{82.96} \\
\textbf{\method{}} & 99.82 & 97.84 & \textbf{98.80} & \textbf{90.17} & \textbf{99.81} & \textbf{97.29} \\
\bottomrule
\end{tabular}
}
\caption{Main held-out detection results. Performance comparison of F1 score and AUC across five attack surfaces. Best results are \textbf{bolded} and second-best are \underline{underlined}.}
\label{tab:main_results}
\end{table}

\subsection{Main Results}

\begin{figure}[t]
    \centering
    \includegraphics[width=\columnwidth]{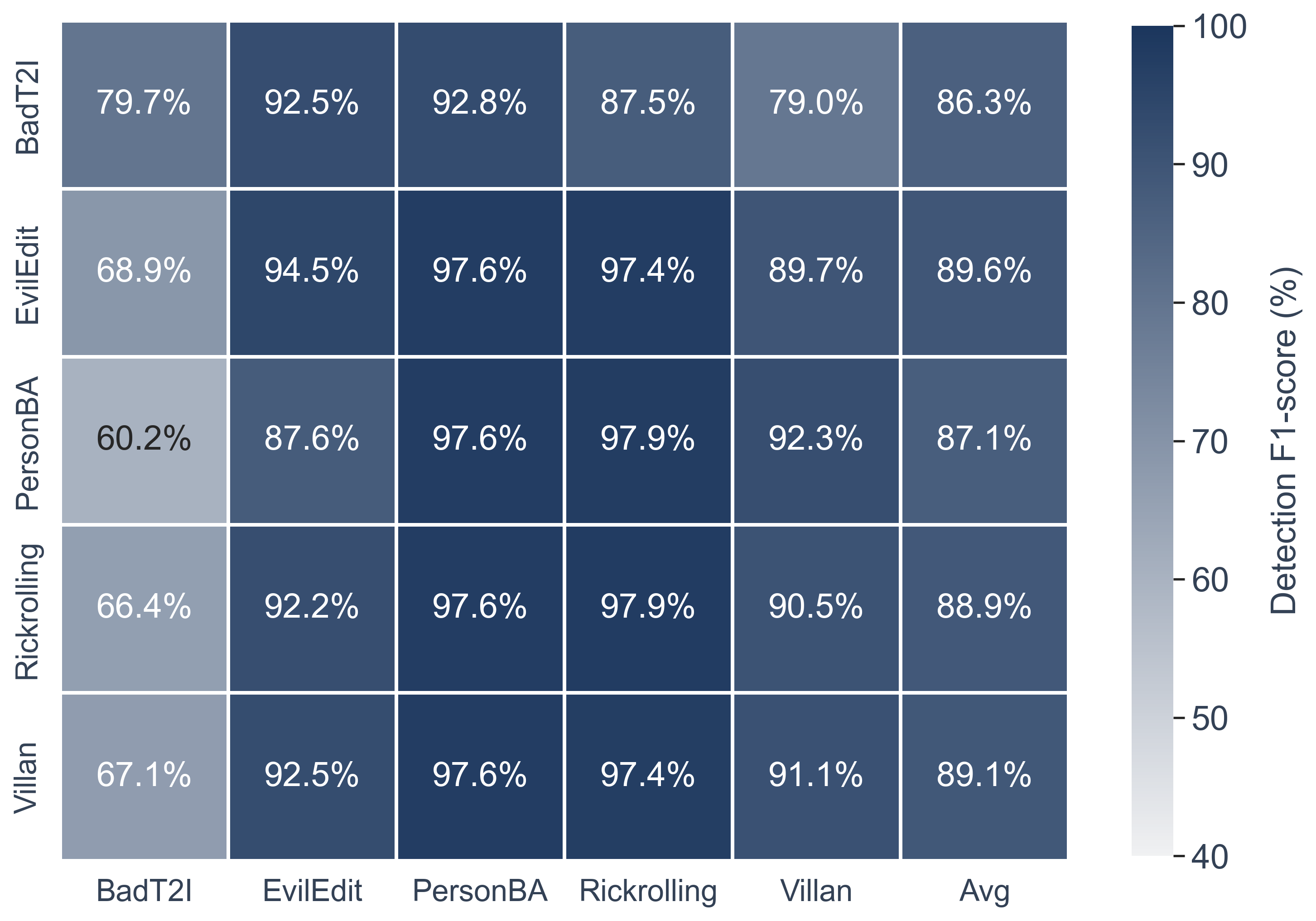}
    \caption{Cross-method generalization F1 score matrix (\%). The row corresponds to the source backdoor method used to calibrate the threshold $\Theta$, and the column corresponds to the target backdoor method evaluated on the test set.}
    \label{fig:generalization_heatmap_f1}
\end{figure}

\paragraph{Backdoor Detection.} Sample-level backdoor detection aims to distinguish benign prompts from those containing backdoor triggers. As shown in Table~\ref{tab:main_results}, existing defenses struggle to achieve consistent success across all attack surfaces; they mostly perform well on Rickrolling and VillanDiffusion, or show localized success like GrainPS on personalization attacks. Attention-based statistical methods (T2IShield-FTT and T2IShield-CDA) fail to generalize to localized parameter edits and poisoning attacks, due to their reliance on coarse-grained attention statistics or structural correlations. Similarly, dynamic attention-based methods (DAA-I, DAA-S) yield low AUCs on BadT2I (57.53\% and 60.38\%) and EvilEdit (75.30\% and 77.47\%), demonstrating the vulnerability of relying purely on temporal attention patterns or special tokens against modern backdoor mechanisms. Conversely, \method{} achieves robust detection across all five attack surfaces, outperforming existing defenses with an average F1 score of 90.19\% and an average AUC of 97.29\%. It maintains strong detection capability on weight-editing and personalization-style attacks, achieving the highest AUC of 99.81\% on the latter. On multimodal poisoning attacks, \method{} obtains the highest AUC of 90.17\% and an F1 score of 74.67\%. The F1 score variation on multimodal poisoning triggers arises from the high variance in trigger-induced anomaly magnitudes, causing some low-intensity backdoor activations to escape detection under the calibrated threshold. Nonetheless, the superior AUC confirms that \method{} consistently extracts highly discriminative features, validating its capability to isolate backdoor traces under diverse attack paradigms.

\begin{table}[t]
\centering
{\small
\begin{tabular}{c@{\hspace{5.5pt}} | @{\hspace{5.5pt}}c@{\hspace{5.5pt}}c@{\hspace{5.5pt}}c@{\hspace{5.5pt}}c@{\hspace{5.5pt}}c@{\hspace{5.5pt}} | @{\hspace{5.5pt}}c}
\toprule
\textbf{Method} & \textbf{Rick.} & \textbf{Villan} & \textbf{Evil} & \textbf{BadT2I} & \textbf{Person} & \textbf{Avg} \\
\midrule
\multicolumn{7}{c}{\textbf{F1 Score (\%) $\uparrow$}} \\
\midrule
HLAA & \underline{92.60} & 85.27 & \textbf{93.65} & \textbf{78.17} & \textbf{94.91} & \underline{88.92} \\
GCTA & 32.65 & \underline{89.09} & 53.10 & 49.70 & 59.55 & 56.82 \\
\textbf{\method{}} & \textbf{96.97} & \textbf{91.60} & \underline{93.11} & \underline{74.67} & \underline{94.60} & \textbf{90.19} \\
\midrule
\multicolumn{7}{c}{\textbf{AUC (\%) $\uparrow$}} \\
\midrule
HLAA & \textbf{99.97} & 94.82 & \textbf{98.89} & \textbf{90.34} & \textbf{99.90} & \underline{96.78} \\
GCTA & 56.46 & \underline{96.24} & 71.18 & 67.15 & 72.33 & 72.67 \\
\textbf{\method{}} & \underline{99.82} & \textbf{97.84} & \underline{98.80} & \underline{90.17} & \underline{99.81} & \textbf{97.29} \\
\bottomrule
\end{tabular}
}
\caption{Module ablation results. Performance comparison when isolating the semantic alignment evidence (HLAA) and the structural consistency graph (GCTA). Best results are \textbf{bolded} and second-best are \underline{underlined}.}
\label{tab:ablation_modules}
\end{table}

\begin{figure*}[t]
\centering
\begin{tabular}{ccc}
\includegraphics[width=0.3\textwidth]{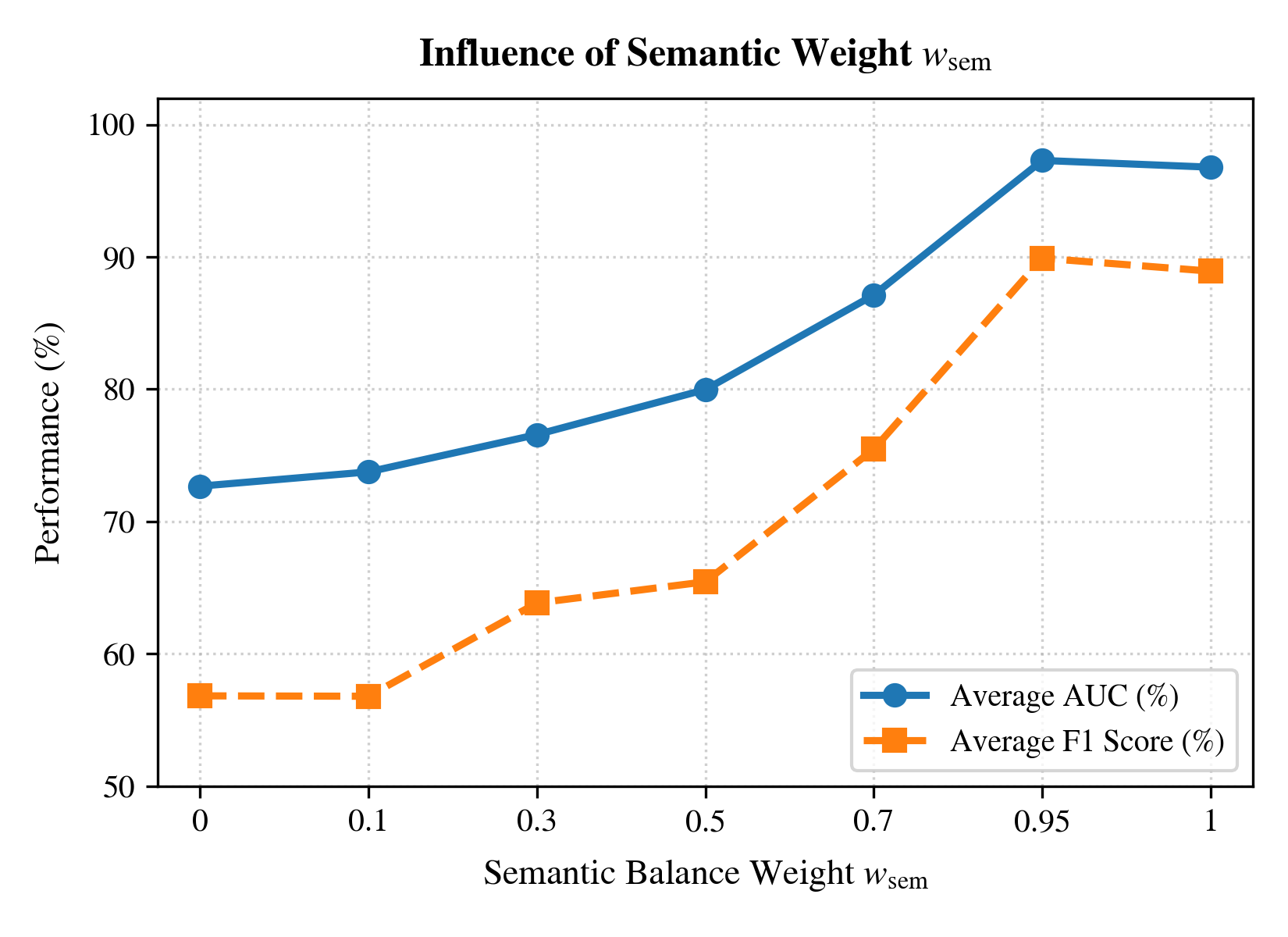} &
\includegraphics[width=0.3\textwidth]{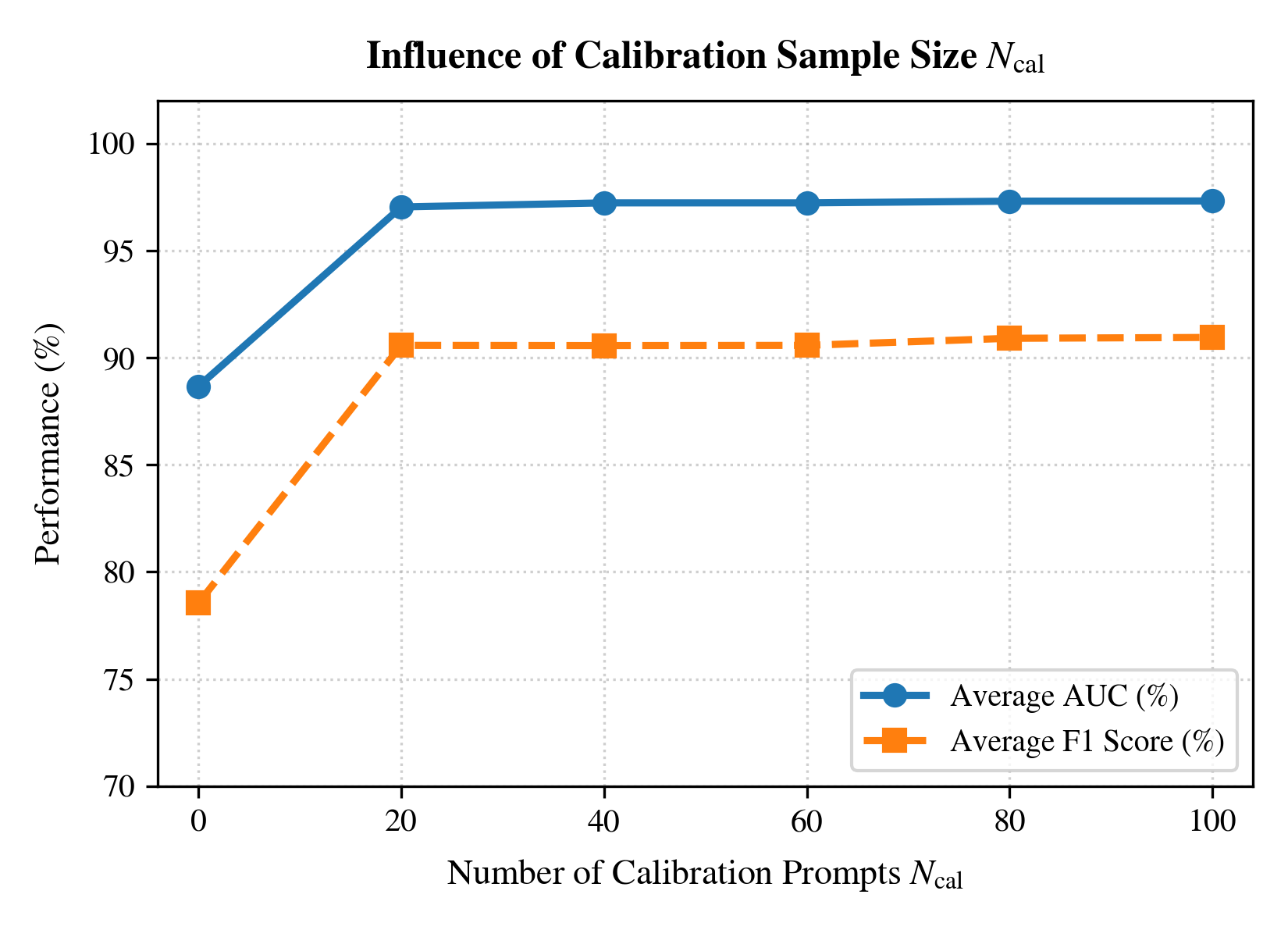} &
\includegraphics[width=0.3\textwidth]{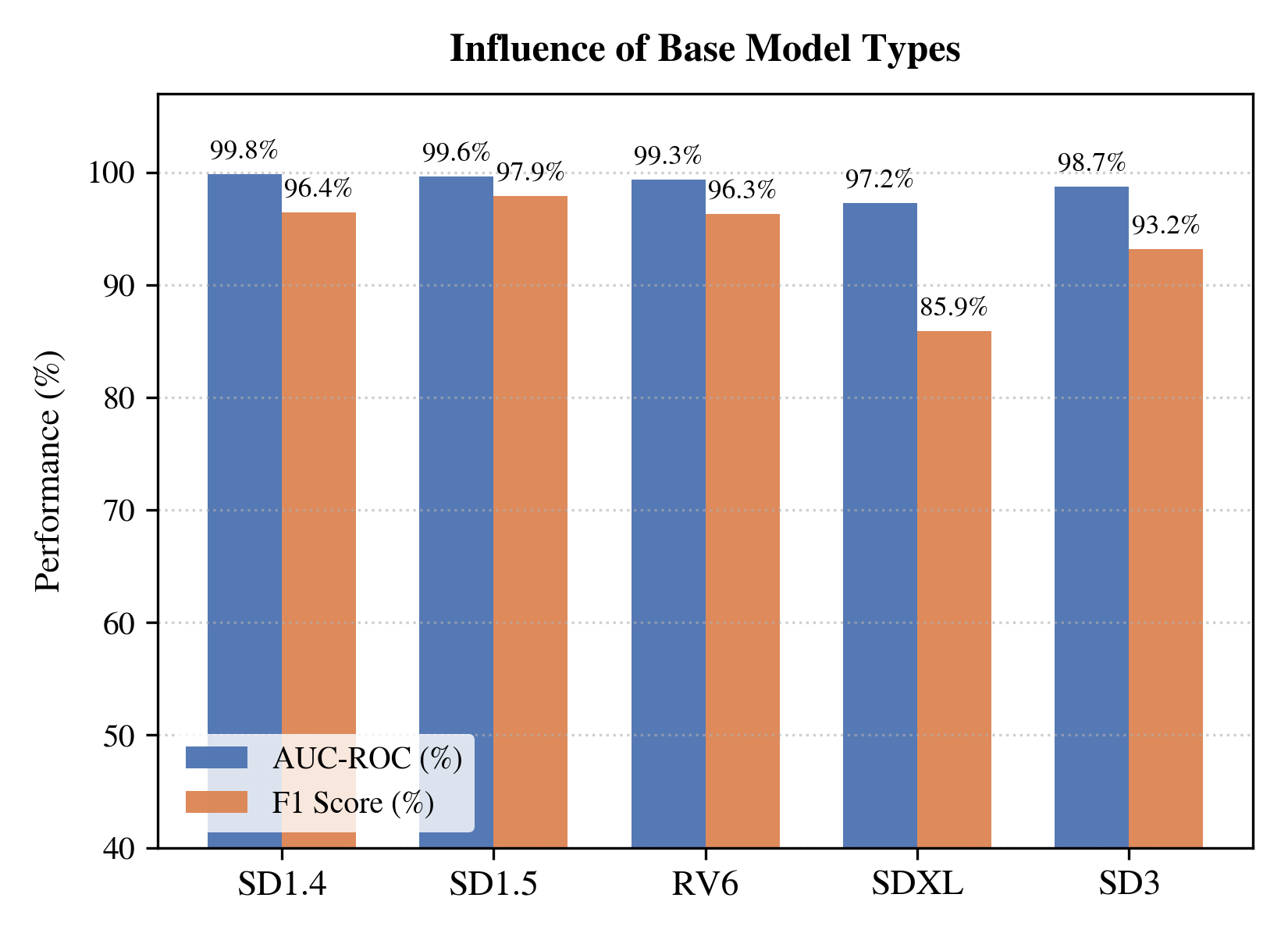} \\
\small (a) Semantic weight $w_{\mathrm{sem}}$ &
\small (b) Calibration size $N_{\text{cal}}$ &
\small (c) Base model types
\end{tabular}
\caption{Ablation study of hyperparameters and base model types on average detection performance.}
\label{fig:ablation_params}
\end{figure*}

\paragraph{Cross-Method Generalization.} To evaluate detection under unknown attacks, we perform a cross-method generalization study by calibrating the threshold $\Theta$ on a source method and testing on unseen target methods. Figure~\ref{fig:generalization_heatmap_f1} shows that \method{} maintains strong generalization across heterogeneous backdoor injection paradigms. Calibrating on weight-editing attacks yields F1 scores that generalize robustly to personalization-style and text-encoder attacks, achieving performance comparable to self-calibration settings. Even when calibrated on multimodal poisoning attacks with high variance, the threshold generalizes well to other unseen attacks. Across all combinations, the average cross-method F1 score reaches 88.22\%. This generalizability stems from our offline Z-score calibration (Eqs.~\ref{eq:zscore}--\ref{eq:detection_cond}), which approximately standardizes clean score distributions across heterogeneous models and maps their detection scores onto a comparable scale for deployment against unknown backdoors.

\subsection{Ablation Study}

This section evaluates the impact of core components, hyperparameters, and base models on \method{}.

\paragraph{The Influence of Core Modules and Semantic Balance Weight ($w_{\mathrm{sem}}$).}
To evaluate the contribution of each module, we compare \method{} under two extreme settings in Table~\ref{tab:ablation_modules}: HLAA only ($w_{\mathrm{sem}}=1.0$) and GCTA only ($w_{\mathrm{sem}}=0.0$). HLAA alone achieves strong baseline performance (96.78\% AUC, 88.92\% F1), confirming semantic misalignment as the primary anomaly signal. Conversely, GCTA alone is less discriminative (72.67\% AUC), but it serves as a crucial regularizer. For instance, under fine-tuning attacks like VillanDiffusion, global concept shifts and diffuse attention often dilute the localized semantic mismatch monitored by HLAA (limiting its F1 to 85.27\%). In such cases, GCTA detects structural topology distortions between linguistic dependencies and spatial layouts, raising the F1 score to 91.60\%.
As shown in Figure~\ref{fig:ablation_params}(a), combining the two views yields optimal results, peaking at $w_{\mathrm{sem}} = 0.95$ (AUC of 97.29\%, F1 of 90.19\%). Performance degrades if we rely too heavily on structural anomalies (such as $w_{\mathrm{sem}} < 0.7$). This confirms that utilizing semantic alignment as the primary signal while using structural topology as a constraint maximizes the overall robustness.

\paragraph{The Influence of Calibration Sample Size ($N_{\text{cal}}$).}
As shown in Figure~\ref{fig:ablation_params}(b), relying on raw anomaly scores without calibration ($N_{\text{cal}}=0$) limits performance to 88.66\% AUC and 78.54\% F1 due to model-specific score variances. However, introducing a small calibration set ($N_{\text{cal}}=20$) sharply boosts performance to 97.03\% AUC and 90.57\% F1 (using an independently sampled clean calibration subset, causing a minor variation from Table~\ref{tab:main_results}). The metrics then stabilize for larger calibration sizes (yielding up to 97.31\% AUC). This confirms the strong sample efficiency of \method{}, requiring merely 20 generic clean prompts to achieve robust, model-agnostic calibration.

\paragraph{The Influence of Base Model Types.}
Given the plug-and-play nature of infected text encoders \citep{struppek2023rickrolling}, we investigate how different base model architectures influence detection performance. Specifically, we replace the original text encoders of various base models with the infected ones. Similar to our primary setup, we calibrate the threshold $\Theta$ on four Rickrolling models and evaluate on the remaining two. As shown in Figure~\ref{fig:ablation_params}(c), \method{} maintains near-perfect detection (above 99.30\% AUC and 96.30\% F1) on similar-scale U-Net models like SD1.5 \citep{rombach2022ldm} and RV6 \citep{rv6}. Notably, this robustness persists upon transitioning to the larger-scale SDXL \citep{podell2023sdxl} and the DiT-based SD3 \citep{esser2024sd3} (AUCs exceeding 97.20\%). This confirms that \method{} is highly resilient to base model variations.

The influences of the temperature parameter ($\tau$), the entropy sensitivity factor ($\gamma$), the structural scaling factor ($\eta$), the denoising steps ($T$), the choice of semantic auditor model, and the token-level pooling strategy are discussed in the extended version.

\section{Discussion}

Compared with previous methods relying on dynamic attention analysis (DAA) or core-and-compositional token alignments (GrainPS), \method{} audits token-level, cross-modal alignments. This design evaluates token-level semantic and structural behaviors to identify localized anomalies, enabling robust sample-level detection. However, several limitations remain. First, \method{} depends on the semantic coverage of the external vision-language auditor, which may struggle with rare or subword-tokenized trigger words. Second, it requires clean prompts to estimate model-specific normalization statistics. Third, the requirement of white-box access to intermediate cross-attention maps limits its applicability in black-box, API-only environments where only final images are accessible. In addition, detecting multimodal poisoning attacks like BadT2I remains challenging due to the subtle anomaly magnitudes of trigger activations. Future work will focus on tackling these hard-to-detect threats and extending the framework to black-box settings.

\section{Conclusion}

In this paper, we introduced \method{}, a backdoor detection framework for text-to-image diffusion models. By intercepting cross-attention maps during denoising, \method{} audits localized semantic alignment via HLAA and evaluates structural topology consistency via GCTA. These token-level anomaly scores are fused, aggregated using a max-over-token pooling mechanism, and calibrated to perform robust sample-level detection. Extensive experiments across five representative backdoor attack scenarios demonstrate that \method{} achieves state-of-the-art detection performance. We hope our semantic-structural topology alignment perspective inspires future research on backdoor defenses, contributing to the deployment of safe and trustworthy generative models.

\section*{Acknowledgments}
This work was supported by the National Natural Science Foundation of China (Nos. 62402117 and 62272463).

\bibliography{references}

\end{document}